\ifdefined\XeTeXrevision
  \RequirePackage[T1]{fontenc}
  
\fi
\documentclass[10pt,conference]{IEEEtran}
\usepackage{times}
\usepackage[numbers]{natbib}
\usepackage{graphicx}
\usepackage{amsmath,amssymb}
\usepackage[hidelinks,bookmarks=true]{hyperref}
\hypersetup{pdftitle={SuperDynamics: Learning Implicit Policies as Continuous-Time Action Functions},
  pdfauthor={Youchao Zhang, Wenqun Wang, et al.},pdfsubject={arXiv preprint},
  pdfkeywords={implicit policies; vision-language-action models; continuous-time control; hypernetworks; slow-fast control}}
\newcommand{\flow}{$\pi_{0.5}$}
\newcommand{\rmotion}{\ensuremath{R^2_{\mathrm{motion}}}}
\newcommand{\rdev}{\ensuremath{R^2_{\mathrm{dev}}}}

\begin{document}
\makeatletter
\let\sd@maketitle\@maketitle
\renewcommand{\@maketitle}{\sd@maketitle
  \vspace{2pt}
  \begin{minipage}{\textwidth}
    \centering\includegraphics[width=\textwidth]{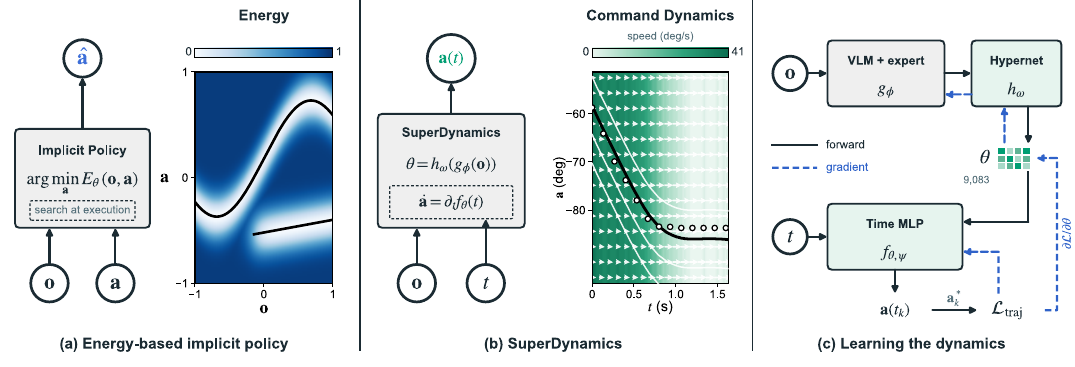}\par\vspace{2pt}
    \setcounter{figure}{0}\refstepcounter{figure}\label{fig:policy}
    \justifying@sd{\footnotesize Fig.~\thefigure.~ Policy representations. (a) An energy-based policy searches $E_\theta(\mathbf{o},\mathbf{a})$ for low-energy actions. (b) SuperDynamics generates $\theta$, defining a command ODE whose solution $\mathbf{a}(t)$ can be queried at any time between two VLM inferences; shading and arrows show its speed and direction field on a held-out segment at 120\,Hz, and circles mark recorded targets. (c) Trajectory errors train $\psi$ and, through $\partial\mathcal{L}/\partial\theta$, the hypernetwork and VLM.\par}
  \end{minipage}\par\vspace{8pt}}
\def\justifying@sd{\leftskip=0pt\rightskip=0pt\parfillskip=0pt plus 1fil\relax}
\makeatother
\title{SuperDynamics: Learning Implicit Policies as Continuous-Time Action Functions}
\author{\parbox{\textwidth}{\centering\normalsize Youchao~Zhang$^{*}$,\ Wenqun~Wang$^{*}$,\ Bingye~Chen,\ Xinyi~Xie,\ Xiuxiu~Zhang,\ Zechen~Wang,\ Hongfei~Niu,\ Yiyu~Ren,\ Houlong~Xiong,\ Youzhang~He,\ Ziyang~Liu,\ Fanghao~Wang,\ Antian~Zhao,\ Peisen~Jia,\ Ruimeng~Yang,\ Junchi~Ma,\ Zhenqi~Qiu,\ Naiting~Zhong,\ Travis~Davies,\ Hao~Dong,\ Qian~Zhu,\ Ran~Cheng\\[3pt]\footnotesize $^{*}$Equal contribution}}
\maketitle

\begin{abstract}
Implicit policies encode structure in a learned function rather than prescribe each action separately. Yet a single representation must accommodate motions with different geometry and timing across tasks. We introduce \emph{SuperDynamics}, which trains a vision-language model (VLM) to construct a local implicit policy at each replan. A hypernetwork maps the current observation to the weights of a time network that directly represents the solution of a continuous-time command ordinary differential equation (ODE). Trajectory errors backpropagate through this differentiable solution and the hypernetwork into the VLM, training the command dynamics and their generator together without controller-weight labels or gradients through the robot. In deployment, feedback closes the loop at replans; between them, the servo samples the same law on its own grid. This slow--fast architecture lets one VLM pass supply a batch of commands at the robot's usable control rate, without a fixed policy grid. On 927 held-out segments, SuperDynamics yields lower arm mean absolute error after three epochs than single-sample flow matching after ten. Swapping the generated weights between recordings at matched progress raises that error from $1.92^\circ$ to $6.64^\circ$. Relative to discrete L1 regression, it reduces mean absolute third finite differences of the commands by 82.2\% while lowering root mean square error and improving velocity agreement. Its fast path can feed new camera frames to the time network between VLM passes, resolving multimodal demonstrations by observation rather than by noise sampling as in flow matching.
\end{abstract}
\IEEEpeerreviewmaketitle

\section{Introduction}
A robot has two clocks: observations trigger decisions, while its servo needs a reference between decisions. Generalist policies scale robot imitation, web knowledge, and cross-embodiment data \cite{brohan2023rt1,brohan2023rt2,padalkar2024oxe,octoteam2024octo,kim2024openvla}, and flow-based VLAs broaden continuous action generation \cite{black2024pi0,intelligence2025pi05}. Tokenization and direct regression improve the action interface \cite{pertsch2025fast,kim2025oft,zhao2023act}; a fixed-grid chunk must be resampled, by a rule outside the learned policy, when the command rate changes.

Implicit behavioral cloning encodes actions implicitly in an energy $E_\theta(\mathbf{o},\mathbf{a})$ whose low-energy regions are the feasible actions (Fig.~\ref{fig:policy}a) \cite{florence2021ibc}; it captures several modes, but every command requires a search over actions at execution. Discretization and vector quantization offer another route to multimodal behavior \cite{shafiullah2022bet,lee2024vqbet}, while diffusion, flow matching, and consistency distillation replace the search with iterative or distilled sampling \cite{chi2023diffusion,lipman2023flow,prasad2024consistency}. Guided decoding and real-time chunking smooth cross-chunk execution; hierarchical or reactive policies split slow decisions from fast updates \cite{liu2024bid,black2025rtc,zhang2024hirt,xue2025rdp}. Our question is different: what should the policy provide to the servo \emph{between} updates?

Minimum-jerk trajectories and movement primitives fix the motion between updates by design \cite{flash1985jerk,ijspeert2013dmp,paraschos2013promp}; neural ODEs integrate a learned field \cite{chen2018node}, and coordinate networks evaluate functions directly \cite{tancik2020fourier,sitzmann2020siren}. Hypernetworks generate task-conditioned networks \cite{ha2017hypernetworks,rezaei2023hyperrl}; HyperVLA obtains one compact policy per task \cite{xiong2025hypervla}. Closest to our work, NIAF \cite{liu2026niaf} likewise lets a VLM modulate a shared SIREN into a continuous action chunk and attributes its smoothness to that parameterization. We test this attribution under matched controls, ask what the generated function encodes, and treat it as one segment of a sampled-data feedback loop.

SuperDynamics keeps the implicit encoding of Fig.~\ref{fig:policy}a but changes what is encoded: instead of an energy over actions, the VLM constructs the dynamics of the reference over time (Fig.~\ref{fig:policy}b). At each replan, a hypernetwork turns learned VLM queries into low-rank updates \cite{hu2022lora} of a time-only network, which defines a command ODE for the coming segment. The network represents the ODE's solution, so each command before the next replan is one evaluation, not a search or iterative denoising. Because the solution is differentiable, errors at every demonstrated time train the dynamics, their generator, and the VLM together (Fig.~\ref{fig:policy}c). The VLM sets the dynamics at the replanning rate; between replans, the servo samples them at its own. Rather than modulating the hidden layers of a periodic basis \cite{liu2026niaf}, the generated low-rank updates reach every layer, including the readout. Three questions follow: do the generated dynamics encode the segment, do they train as fast as actions, and do they reduce rapid command changes without erasing amplitude and timing?

Implicit policies capture structure that explicit action lists miss, yet one fixed implicit function must serve motions whose geometry and timing differ across tasks. SuperDynamics instead lets the VLM construct the implicit policy itself, once per segment. Our contributions are:
\begin{enumerate}
\item \textbf{VLM-constructed dynamics ODEs.} At each replan, the VLM constructs a segment-specific command ODE that acts as a local implicit policy: a hypernetwork maps VLM features to low-rank updates of a shared time network, whose output is the ODE's solution. Replacing only the generated dynamics raises arm error from $1.92^\circ$ to $6.64^\circ$, so they encode the motion of the segment.
\item \textbf{End-to-end gradient flow through the ODE solution.} The solution is differentiable in its parameters, so one trajectory loss backpropagates through the ODE, the hypernetwork, and the VLM, and optimizes the dynamics and their generator jointly, without controller-weight labels or a differentiable plant. Training thereby constructs the control law of a sampled-data loop closed at each replan. It also converges faster: after three epochs the error is below that of flow matching after ten.
\item \textbf{Continuous-time commands in a native slow--fast system.} One VLM pass yields a continuous-time law that the servo samples at any rate up to its own, with no fixed grid to resample; the VLM forms the slow loop and the time network the fast one. Against discrete regression with the same backbone and update budget, and with no smoothness loss, the commands have 82\% smaller third finite differences, unchanged amplitude, and better velocity and arrival timing.
\item \textbf{Resolving multimodal actions through fast visual feedback.} The generated dynamics ODE is a lightweight network that can also accept the latest camera features between two VLM inferences. These features come from the vision encoder alone, which runs much faster than a full VLM pass, so the law receives visual feedback at a higher rate without rerunning the VLM. This feedback offers a promising way to resolve multimodal actions: when demonstrations share a first frame, the law follows the branch that later views reveal, whereas flow matching selects a branch by noise sampling, independent of the scene.
\end{enumerate}
Sections~\ref{sec:method}, \ref{sec:exp}, and~\ref{sec:fast} build and test these components.

\section{Method}
\label{sec:method}
\subsection{Generating a segment control law}
Let $o_j=(I_j,\ell_j,s_j)$ contain three camera views, an instruction, and the 24-dimensional joint and gripper state. Four learned queries $Q$ read the image and text prefix through the \flow{} backbone and action expert $g_\phi$. The expert's flow time is fixed to one. A hypernetwork $h_\omega$ (LayerNorm and a linear head) generates one parameter vector \cite{ha2017hypernetworks,xiong2025hypervla}:
\begin{equation}
 z_j=\operatorname{vec} g_\phi(o_j,Q),\qquad \theta_j=h_\omega(z_j).
 \label{eq:gen}
\end{equation}
Four 1,024-dimensional features give $z_j\in\mathbb{R}^{4096}$. For input and output widths $n_i,m_i$, each layer receives $r(n_i+m_i)+m_i$ numbers: factors $U_{ji},V_{ji}$ with $r=8$ columns and bias increment $\Delta b_{ji}$. This emits 9,083 numbers rather than the 77,339 weights and biases of the three dense layers. With shared weights $\psi$, the update follows \cite{hu2022lora}:
\begin{equation}
 W_{ji}=W_i^0+\frac{U_{ji}V_{ji}^{\mathsf T}}{\sqrt{r n_i}},\qquad
 b_{ji}=b_i^0+\Delta b_{ji}.
 \label{eq:weights}
\end{equation}
The time features $h_0=\gamma(\tau)$ concatenate $\tau$ with $\sin(q\pi\tau)$ and $\cos(q\pi\tau)$ for $q=1,\dots,8$ \cite{tancik2020fourier}. Define the two hidden layers as $h_i=\sigma_i(W_{ji}h_{i-1}+b_{ji})$, $i=1,2$, where $\sigma_i$ applies LayerNorm and GELU. The $17$--$256$--$256$--$27$ MLP returns $f_{\theta_j,\psi}(\tau)=W_{j3}h_2+b_{j3}$.

\begin{figure*}[!t]
\centering
\includegraphics[width=\textwidth]{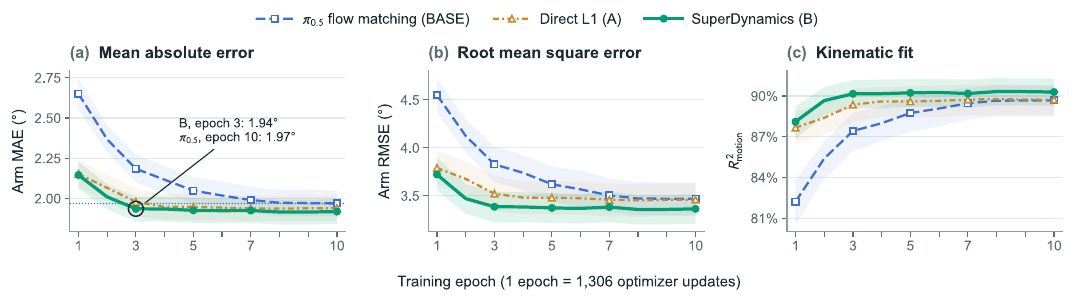}
\caption{Held-out arm MAE, RMSE, and kinematic fit \rmotion{} versus epoch (1 epoch = 1,306 optimizer updates). The circle marks B at epoch three, below BASE at epoch ten (dotted). Shading: 95\% recording-bootstrap confidence intervals (CIs).}
\label{fig:convergence}
\vspace{4pt}
\includegraphics[width=\textwidth]{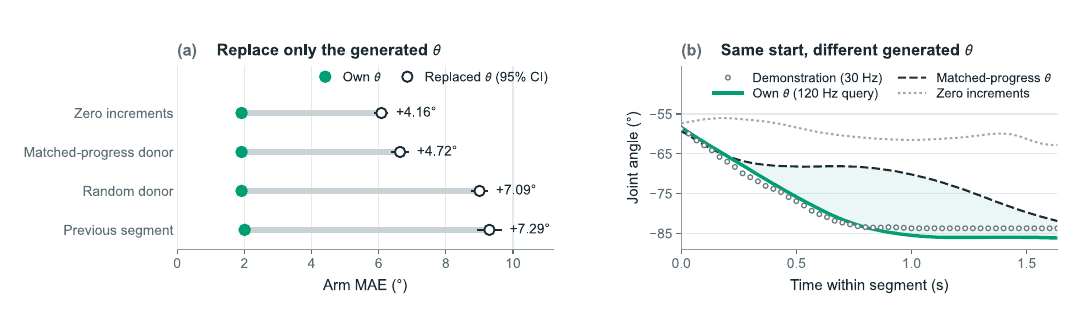}
\caption{Replacing only $\theta$, with start state, time grid, and shared weights fixed. (a) Own versus replaced MAE; labels give the paired increase, whiskers the 95\% CI. (b) One arm joint, chosen by demonstrated amplitude, not model error.}
\label{fig:theta}
\end{figure*}
\subsection{Command ODE and choice of sampling grid}
At elapsed time $t$ (seconds), $\tau_j(t)=(d_j+\nu t)/53$, with data rate $\nu=30$\,Hz, horizon $H=50$, and observation age $d_j\in\{0,1,2,3\}$ (zero at test time). The law is used only until the next VLM inference, $t\in[0,T_{j+1}-T_j]$, which must lie within the trained horizon $(H-1)/\nu\approx1.63$\,s. $D f+c$ restores units; $Ps_j$ adds the start state to relative coordinates:
\begin{align}
 a_j(t) &= D f_{\theta_j,\psi}(\tau_j(t))+c+Ps_j, \label{eq:readout}\\
 \dot a_j(t) &= \frac{\nu}{53}D\,\partial_\tau
                         f_{\theta_j,\psi}(\tau_j(t)). \label{eq:ode}
\end{align}
Equation~\eqref{eq:readout} solves the nonautonomous command ODE~\eqref{eq:ode} from $a_j(0)$; it describes the commanded reference. Flow matching instead integrates a shared field in \emph{generative} time \cite{lipman2023flow}; unlike movement primitives \cite{ijspeert2013dmp}, we impose no attractor. After one VLM pass, evaluate all $t_k=k/f_c\le T_{j+1}-T_j$ in one MLP batch. The within-segment command step is bounded by
\begin{equation}
 \|a_j(t_{k+1})-a_j(t_k)\|\leq \frac{\sup_t\|\dot a_j(t)\|}{f_c}.
 \label{eq:sample}
\end{equation}

\subsection{Learning the law from trajectory errors}
At training times $\tau_{jk}=(d_j+k)/53$, let $f_k=f_{\theta_j,\psi}(\tau_{jk})$ and $e_{jk}=f_k-D^{-1}(a^*_{jk}-c-Ps_j)$ for demonstrated command $a^*_{jk}$. With $\lambda=1.05/(27H)$ and $J_\eta y=\partial y/\partial\eta$, the single-law loss and accumulated gradients are
\begin{align}
 \mathcal L_j &= \lambda\sum_{k=0}^{H-1}\|e_{jk}\|_1,\label{eq:loss}\\
 v_\eta &= \lambda\sum_{k=0}^{H-1}(J_\eta f_k)^{\mathsf T}\operatorname{sign}(e_{jk}),
 \quad \eta\in\{\theta_j,\psi\}.\label{eq:grad}
\end{align}
With the zero subgradient at zero residual, the chain rule gives
\begin{equation}
\begin{aligned}
 \nabla_\psi\mathcal L_j &= v_\psi,\\
 \nabla_\omega\mathcal L_j &= (J_\omega h_\omega)^{\mathsf T}v_{\theta_j},\\
 \nabla_\phi\mathcal L_j &= (J_\phi z_j)^{\mathsf T}(J_{z_j} h_\omega)^{\mathsf T}v_{\theta_j}.
\end{aligned}
\label{eq:chain}
\end{equation}
The same signal trains the queries; $\theta_j$ is never a free variable. Every residual acts on one law shared by all query times, so fixing one tick reshapes the whole trajectory, without bounding derivatives. There are no controller-weight labels or smoothness penalties.

\subsection{Constructing a law for sampled-data feedback}
\label{sec:loop}
Let $x$ be the robot--environment state, $m$ its measurement map, and $F$ the plant with tracking dynamics. Ignoring latency, at replan time $T_j$ generate $\theta_j$ from $(m(x(T_j)),\ell_j)$ using Eq.~\eqref{eq:gen}. With disturbance $w$, the held reference drives the plant until the next replan:
\begin{equation}
 \dot x(T_j+t)=F\big(x(T_j+t),a_j(t_k),w\big),
 \quad t\in[t_k,t_{k+1}).\label{eq:loop}
\end{equation}
Integrating to $T_{j+1}$ gives $x_{j+1}=\Phi(x_j,a_j,w)$, with $x_j=x(T_j)$. The next law depends on $m(x_{j+1})$, closing the outer loop; B takes no new observations within a segment. Equation~\eqref{eq:loss} fits a reference generator \emph{for} this loop from recorded commands, with no rollout through $\Phi$ or derivative of $F$.

\begin{figure*}[!t]
\centering
\includegraphics[width=\textwidth]{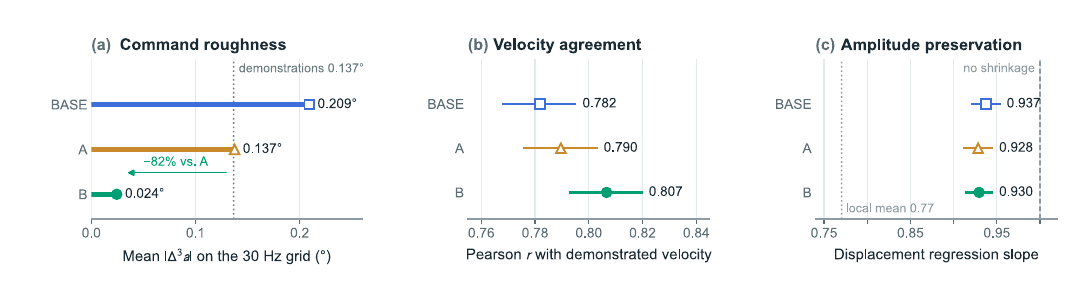}
\caption{(a) Mean absolute third finite difference of the 30\,Hz commands within a segment, a discrete proxy for command jerk. (b) Velocity correlation on the 75\% of segments with largest terminal displacement. (c) Displacement regression slope after the first ten steps, across all segments; 1 denotes no shrinkage. Whiskers: 95\% CIs.}
\label{fig:smoothness}
\vspace{4pt}
\includegraphics[width=\textwidth]{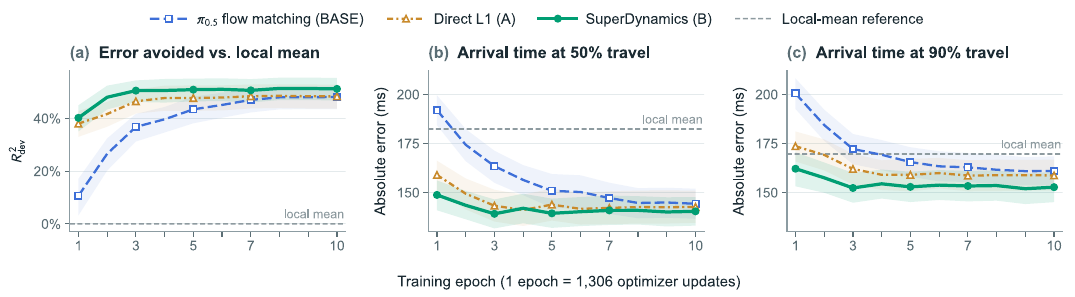}
\caption{(a) \rdev{}: fraction of the local-mean trajectory's squared error avoided. (b,c) Error in the time to reach 50\% or 90\% of terminal displacement (1 tick at 30\,Hz = 33.3\,ms), on each method's valid subset; dashed: local mean. Shading: 95\% CIs.}
\label{fig:timing}
\end{figure*}
\section{Experiments}
\label{sec:exp}
\paragraph{Protocol and controls}
The offline study uses 800 training demonstrations and 57 unseen recordings of hanger placement. We divide the latter into 927 non-overlapping 50-step segments at 30\,Hz. Each method sees only the initial observation and predicts the full horizon, without expert measurements after the segment starts. We score the same 14 arm coordinates against recorded commands. All models start from the same pretrained backbone and share data, a base optimizer and schedule, and batch size 512. We use 2,000 paired bootstrap resamples of recordings, not individual ticks, to account for dependencies within each recording.

\textbf{BASE} retains \flow{}'s flow-matching MSE and uses ten Euler steps per inference sample. \textbf{A} regresses 50 actions with the same backbone, 50 learned queries, and L1. It controls for ACT-style direct supervision \cite{zhao2023act}, without ACT's variational model or temporal ensembling. \textbf{B} changes the output to generated parameters and still trains from command errors. Data and update budget are matched; model size and augmentations follow each method's default configuration.

\paragraph{Convergence and fidelity}
Figure~\ref{fig:convergence}(a) compares equal numbers of optimizer updates. After 1,306 updates, MAE for BASE/A/B is $2.652/2.153/2.147^\circ$. Both direct-supervision variants improve early. By epoch three, B reaches $1.936^\circ$, below the single-sample BASE result of $1.970^\circ$ at epoch ten (3,918 versus 13,060 updates). At epoch ten B's MAE is lower than BASE by $0.051^\circ$ (CI $[0.023,0.081]$); the B--A interval crosses zero.

Panels (b,c) test whether the gain survives metrics that weight large residuals. Final RMSE for BASE/A/B is $3.469/3.461/3.364^\circ$; B is $0.097^\circ$ below A (CI $[0.032,0.162]$). Kinematic fit increases from 89.72\% for A to 90.29\% for B. This score is one minus the ratio of squared prediction error to that of holding the start state. 

\paragraph{Do the weights carry the motion?}
Figure~\ref{fig:theta}(a) isolates the generated parameters: the start state, normalization, time grid, and shared weights stay fixed. Removing the increments raises MAE from $1.919^\circ$ to $6.083^\circ$; a random donor raises it to $9.005^\circ$. A donor from a different recording at matched fractional progress still gives $6.638^\circ$, an increase of $4.719^\circ$ (CI $[4.468,4.975]$). Reusing the previous segment's weights raises MAE from $2.011^\circ$ to $9.298^\circ$ on 870 segments. In panel (b), changing the weights shifts the timing and shape of the reference without moving the input anchor. The weights carry segment-specific motion beyond joint state or phase.

\begin{figure*}[!t]
\centering
\begin{minipage}[t]{0.485\textwidth}\centering
\includegraphics[width=\linewidth]{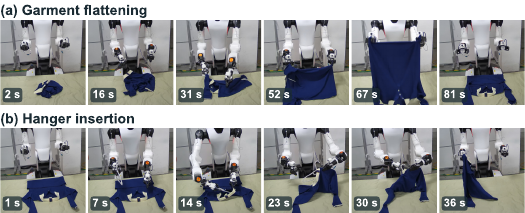}
\caption{Two real-robot executions, one independent trial per row. (a) The robot lifts and spreads the garment. (b) Starting with a prepared garment and a hanger, the robot inserts the hanger. Times are from the start of each monitoring video.}
\label{fig:robot}
\end{minipage}\hfill
\begin{minipage}[t]{0.485\textwidth}\centering
\includegraphics[width=\linewidth]{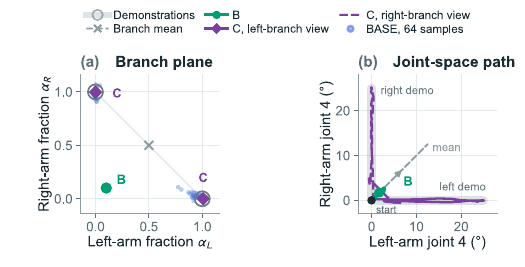}
\caption{Two demonstrations share the first frame, then move only the left or only the right arm. (a) Each marker is one 5\,s prediction, projected onto the left- and right-arm branch displacements. (b) Joint-space path of left- versus right-arm joint 4, starting at the origin; each demonstration moves along one axis. B stays near the start, between the branches; C follows the axis of the branch its later camera view shows.}
\label{fig:modes}
\end{minipage}
\end{figure*}
\paragraph{Command variation}
In Fig.~\ref{fig:smoothness}(a), we prepend the observed anchor to each sequence and average the magnitude of its third finite differences at the common 30\,Hz rate. Values are $0.13660^\circ$ for demonstrations and $0.20922/0.13749/0.02445^\circ$ for BASE/A/B. The discrete L1 control nearly matches the demonstrated value. B reduces it by 82.2\% relative to A and 88.3\% relative to BASE, without a post-filter or a smoothness loss.

Panel (b) tests whether this reduction comes from flattening the motion. The 75\% of segments with largest demonstrated terminal displacement give velocity correlations of 0.782/0.790/0.807 for BASE/A/B. The paired B--A gain is 0.0170 (CI $[0.0125,0.0214]$). Correlation is insensitive to amplitude, so we also compare predicted to demonstrated displacement across all segments: the through-origin slopes after the first ten ticks are 0.937/0.928/0.930 (panel c). Thus B improves velocity agreement without appreciably shrinking motion relative to A. These measures characterize the reference sent to the servo.

\paragraph{Motion beyond the local mean}
If a smoother predictor only reproduces a typical trajectory, it should not explain the variation among nearby starts. The reference averages 50-step displacements from the 64 nearest of 126,303 training windows in standardized start-state space; it has $2.701^\circ$ MAE. Figure~\ref{fig:timing}(a) shows the fraction of the reference's squared error avoided by each policy. BASE/A/B avoid 10.64/38.01/40.20\% of the reference error at epoch one; by epoch ten the values are 48.07/48.32/51.17\%. B's final gain is 3.10 percentage points over BASE (CI $[0.92,5.24]$) and 2.85 over A (CI $[0.94,4.79]$). BASE also learns beyond the local mean; B removes more of the remaining error.

\paragraph{Timing rather than just displacement}
Panels (b,c) compare the times at which predicted and demonstrated joint displacements first reach 50\% or 90\% of their respective terminal displacements. We test 5,892 segment--joint pairs with terminal travel of at least $5^\circ$ and 80\% of peak travel. Predictions must match the sign and reach 30\% of the travel (about 95\% coverage).

At epoch one B has lower arrival-time error than both comparators: its 50\%/90\% errors are 148.8/162.2\,ms versus BASE's 192.0/200.5\,ms and A's 159.0/173.6\,ms. At epoch ten the 90\% errors for BASE/A/B are 161.0/158.7/152.7\,ms. B--BASE is $-8.3$\,ms (CI $[-13.1,-3.2]$); B--A is $-6.0$\,ms (CI $[-11.8,-0.6]$). The final 50\% intervals cross zero. The advantage narrows with training, and peak-speed timing differs: B is worse than BASE at epoch one (376.5 versus 340.4\,ms); the final difference interval crosses zero.

\paragraph{Real-robot executions}
Figure~\ref{fig:robot} shows two independent trials from one B checkpoint jointly fine-tuned on both tasks, separate from the single-task model scored in Figs.~\ref{fig:convergence}--\ref{fig:timing}. The generated reference drives successive bimanual motions in both trials.

\section{Deployment and Scope}
\paragraph{Reference rate versus feedback rate}
With one VLM pass, the host evaluates an array of times in one MLP batch. We evaluate the reference offline on a 120\,Hz time grid (Fig.~\ref{fig:policy}b); on hardware the robot executes 32 of 50 commands at 30\,Hz before the next replan. A denser query grid removes the need to resample a 30\,Hz output, while the perception loop keeps its own rate. The achievable rate is then set by latency, jitter, and servo bandwidth rather than by the policy.

\paragraph{Continuity across replans}
Denser evaluation tightens the within-segment bound in Eq.~\eqref{eq:sample}; continuity between consecutive laws is a separate property. A continuous handoff in the idealized loop requires $a_j(T_{j+1}-T_j)=a_{j+1}(0)$, and preserving velocity also requires matching endpoint slopes. Both conditions are differentiable in $\theta$ and can be added to Eq.~\eqref{eq:loss} as handoff terms, a natural extension that synchronized command and joint logs at varied rates would quantify.

\paragraph{Scope of the comparisons}
The early advantage is measured in optimizer updates, the standard unit for matched-budget comparison. Our evaluation centers on matched offline controls, complementary to the benchmark success rates reported in \cite{liu2026niaf}. Averaging eight BASE samples yields $1.927^\circ$ MAE versus B's $1.919^\circ$; the main comparison uses single samples. For ambiguous demonstrations, Section~\ref{sec:fast} adds fast visual feedback. 

\section{Extension: A Fast Visual-Feedback Path}
\label{sec:fast}
\paragraph{When the first frame is ambiguous}
B maps one observation to one law. For two equally weighted trajectories with the same initial observation, any prediction between their targets in each coordinate minimizes the L1 loss. B can thus output a compromise absent from the demonstrations. Variant \textbf{C} conditions the time network on the latest camera features $z$ and their time $t_z$, without rerunning the VLM. This path reuses the VLM's SigLIP encoder (five pooled tokens per camera and a projection to 64 dimensions). Training pairs a segment with a later camera observation and supervises only times $t\ge t_z$ when visual feedback is present. Dropping that input in 30\% of segments retains a time-only mode.

\paragraph{Two-branch test}
We fit B and C for 600 updates to two 5\,s synthetic trajectories with identical initial images, joint states, and instructions. One trajectory moves only the left arm and the other only the right (Fig.~\ref{fig:modes}). Later images are replayed from existing recordings, not rendered from the synthetic actions, so the test isolates conditional fitting. We report RMSE over the 14 arm joints and the full trajectory. B's normalized L1 is 0.0009 above the two-target lower bound, yet its output reproduces only 10\% of each branch's displacement in the projection. Its nearest-branch RMSE is $6.06^\circ$, versus $4.71^\circ$ for the branch mean. Given the left or right branch's later images, the same C model follows the corresponding branch at $0.48^\circ$ or $0.58^\circ$ RMSE. Swapping the images swaps the branch; without them C's nearest-branch RMSE is $3.75^\circ$. Flow matching samples both branches (34 left and 30 right out of 64 samples). C resolves ambiguity that later observations reveal, without changing the slow replanning interface.

\section{Conclusion}
SuperDynamics changes what the action model hands to the servo: generated motion dynamics instead of a fixed list. One trajectory loss trains the dynamics and the VLM that constructs them. Beyond the faster early convergence of direct supervision, the representation adds segment-specific dynamics, lower within-segment variation, and better velocity and late-arrival agreement.

The architecture is a native slow--fast system. The VLM constructs the dynamics once per segment, and until the next inference the time network evaluates them at whatever rate the servo accepts, so tracking and communication, not the policy's output grid, bound the command rate. In the synthetic test, the fast visual path (C) selects the branch revealed by later observations. Because supervision attaches to time, data recorded at different rates could train one model at their own timestamps, and at inference one expert pass and a batched time-network evaluation replace ten sequential expert evaluations in our flow-matching baseline. Future work will examine this scaling potential through mixed-rate pretraining and high-rate tracking.

\raggedbottom
\renewcommand{\bibfont}{\footnotesize}
\setlength{\bibsep}{1pt plus 0.3ex}
\bibliographystyle{plainnat}
\bibliography{references_motion}
\end{document}